\documentclass[journal]{IEEEtran}
\usepackage{amsmath,amssymb,graphicx,booktabs,url,tipa}
\usepackage[T1]{fontenc}
\usepackage[hidelinks,breaklinks=true]{hyperref}

\newcommand{\talg}{\ensuremath{t_{\mathrm{alg}}}}
\newcommand{\tcmp}{\ensuremath{t_{\mathrm{cmp}}}}
\newcommand{\tbuf}{\ensuremath{t_{\mathrm{buf}}}}

\title{Future-Context Requirements for Streaming Accent Conversion:\\
A Controlled Study Using Causal Phone Translation}
\author{Dipesh~Tripathi%
\thanks{D. Tripathi is with the University of South Dakota, Vermillion, SD,
USA (e-mail: dipesh.tripathi@coyotes.usd.edu).}%
\thanks{Harness, causality audit, sweep configurations, analysis scripts with
self-tests and per-condition hypothesis dumps:
\url{https://github.com/Dipeshtripathi13/streaming-fac-lookahead}. Data is
L2-ARCTIC~\protect\cite{l2arctic2018} via \texttt{KoelLabs/L2Arctic}. Given
that corpus's CC-BY-NC-4.0 licence, we conservatively release configurations
rather than model weights.}}

\begin{document}
\bstctlcite{IEEEtranBSTCTL}
\maketitle

\begin{abstract}
\noindent
Streaming foreign accent conversion (FAC) systems choose a lookahead budget and
report a single end-to-end latency, but to our knowledge prior streaming FAC work has not densely swept that budget
while separately reporting algorithmic and computational latency. We train a causal phone translator in a 16-point main sweep from 0 to 640\,ms, augmented with five targeted budgets around the diminishing-return region (21 in all),
with every other factor held fixed, and report five principal empirical
results. First,
phone-translation PER decreases smoothly with lookahead at $-0.045$ phone error rate (PER) per
doubling ($R^2=0.98$) with \emph{no locatable knee}: a piecewise fit is
preferred under every axis treatment we tried, yet the breakpoint moves between
40 and 180\,ms and even the narrowest bootstrap interval spans 2.6 octaves.
Instead of a knee we identify \emph{saturation onset} at ${\approx}340$\,ms:
with the grid completed to 20\,ms spacing over 200--360\,ms, and against a
fixed-seed repeatability floor measured from deliberate repeats
($2\sigma=0.0029$), the $340\rightarrow360$\,ms increment is the first to buy
less than that floor, and the average per-20\,ms gain stays below it
thereafter. Propagating the floor's bootstrap interval moves the onset over
300--480\,ms. At the 40\,ms lookahead used by PHONOS's translator, our probe
retains a further 45.3\% relative PER reduction between 40 and 340\,ms.
Second, a pre-specified hypothesis that vowels and approximants would benefit
more from future context than stops, fricatives, affricates and nasals is
\emph{not supported}: all seven manner classes improve by
52--72\% relative, and the between-group difference is smaller than the
dispersion among classes within the groups. Bootstrapping over the six test
speakers rather than over phone tokens, that difference is $+0.040$ with a 95\%
interval of $[-0.010, +0.101]$. It still fails when errors are reweighted by a synthesised spectral-distortion
proxy for acoustic cost, so this is not an artefact of PER charging every error
equally. Third, canonical-phone prediction benefits more from future context than
realized-phone transcription at matched capacity ($-0.045$ against $-0.029$
PER per doubling, $1.55\times$), and within the canonical-phone arm the benefit is
$1.32\times$ larger in absolute PER slope at canonical-deviation positions
(substitutions and deletions in the g2p--IPA alignment). Fourth, repeating the sweep on a second causalised encoder (wav2vec 2.0 base),
tapped at its own selected phonetic layer, changes the answer: it starts within
$0.011$ PER of WavLM at $L{=}0$ yet gains only $3.9\%$ relative from $640$\,ms
of lookahead against WavLM's $63.3\%$, and where WavLM is smooth and
log-linear ($R^2=0.99$) its response is weak and non-monotonic ($R^2=0.10$),
bottoming out at $160$\,ms and rising again, a pattern reproduced at a
second seed; at five times the training budget the $0/160/640$\,ms ordering is
unchanged and its endpoint gain shrinks to $+1.8\%$ against WavLM's
$+65.8\%$. Neither the measured exchange
rate nor the detailed curve shape is a universal property of the task. Fifth, per-chunk compute depends only weakly on
lookahead, moving at most $1.9\%$ on an Apple M4 and $7.6\%$ on an ARM64 Linux
host across a $17\times$ change in algorithmic latency. That is a weak
empirical dependence over the tested range,
subject to the throughput constraint $\tcmp<c$. We release the harness and the per-condition outputs.
\end{abstract}


\section{Introduction}

Streaming FAC is established. PHONOS~\cite{phonos2026} runs at
${\leq}40$\,ms lookahead and reports an 81\% reduction in non-native accent
confidence. What prior work does not provide is a dense characterisation of \emph{why} 40\,ms, what it
costs in quality, or what any of it does on hardware that is not a datacentre
GPU.

Three gaps motivate the study.

\textbf{The budget is chosen, not characterised.} PHONOS \emph{states} 40\,ms
and publishes no ablation showing 40\,ms is necessary or sufficient;
TVTSyn~\cite{tvtsyn2026} fixes 4 future tokens ($\approx$80\,ms) without
varying them. DarkStream~\cite{darkstream2025} does ablate, over three points
$\{0, 140, 280\}$\,ms, and finds the third buys
$<$1pp. But three points scored on anonymisation accuracy cannot tightly
localise where returns stop, which is the question a deployment budget actually asks.
``What would 160\,ms buy you'' still has no published answer.

\textbf{Algorithmic and computational latency are reported fused.} A figure
such as PHONOS's ``${<}241$\,ms on a single GPU''~\cite{phonos2026} combines a
modelling choice with
unstated inference and buffering costs. A reader cannot tell whether a faster
chip would help. We decompose throughout as
\begin{equation}
t_{\mathrm{e2e}} = \underbrace{c + L}_{t_{\mathrm{alg}}} + t_{\mathrm{cmp}} + t_{\mathrm{buf}},
\label{eq:decomp}
\end{equation}
where $c$ is chunk size, $L$ is lookahead, \tcmp{} is per-chunk compute and
\tbuf{} is I/O and jitter buffering. The $c{+}L$ form assumes a block-emission
convention: output for a chunk is produced only once the whole $c$\,ms chunk
and its $L$\,ms of future context have arrived. Conventions that emit
frame-synchronously, or that charge only the lookahead, give a different
constant; we state ours so the terms can be re-derived under another. \talg{} is inherent: it is the delay on an
infinitely fast machine, because the model refuses to emit the frame ending at
time $t_n$ until it has observed input through $t_n{+}L$. In frames that is
$N_L=\lceil L/h\rceil$ of them at hop $h$, and \S\ref{sec:quant} returns to the
consequences of the rounding. \tcmp{} is implementation- and hardware-dependent and can be
reduced through optimization or faster hardware.

\textbf{Degradation is reported in aggregate.} Existing results are
utterance-level MOS, WER or accentedness. We found no prior streaming FAC study
reporting lookahead sensitivity by phonetic manner class.

Our contributions:
\begin{enumerate}\itemsep1pt
\item A latency--accuracy characterization of a causal phone-translation probe
      for streaming FAC across 21 lookahead budgets (a 16-point main sweep
      plus five targeted additions), reporting an average
      exchange rate and a floor-relative saturation region rather than an
      unidentifiable knee (\S\ref{sec:rq1}).
\item A negative result on a pre-specified phoneme-class hypothesis
      (\S\ref{sec:rq2}).
\item Evidence that canonical-phone prediction benefits more strongly from
      lookahead than realized-phone transcription under matched capacity, and
      that this holds within a single arm, with the association surviving
      speaker-level resampling, leave-one-speaker-out and within-phone
      stratification for
      phone identity (\S\ref{sec:rq3}).
\item A cross-encoder test showing that neither the exchange rate nor the
      detailed curve shape transfers from WavLM base+ to wav2vec 2.0 base,
      replicated at a second seed (\S\ref{sec:encoder}).
\item Two patches that make a masked SSL encoder causal, with
      truncation-based causality verification (\S\ref{sec:causal}).
\item Three documented measurement failures, each of which produced plausible
      output before being caught (\S\ref{sec:lessons}).
\end{enumerate}

\section{Related work}

Streaming FAC is established. Nguyen et al.~\cite{nguyen2025streaming} present
a streaming non-autoregressive accent-conversion system on an Emformer encoder,
demonstrating streaming feasibility; PHONOS~\cite{phonos2026}
subsequently targets much lower latency with bounded future context. Neither
characterises how quality varies with that context, which is the axis we
isolate. PHONOS, TVTSyn~\cite{tvtsyn2026} and DarkStream~\cite{darkstream2025}
come from one group and pair conversion with speaker anonymisation, and two
report more than is sometimes credited. TVTSyn gives CPU as well as GPU latency
($\approx$132 and $\approx$79\,ms at 60\,ms chunk), so a CPU number is not
unpublished; a CPU latency--\emph{quality} curve is. DarkStream ablates
look-ahead over $\{0,140,280\}$\,ms and selects 140\,ms because the extra
140\,ms buys $<$1pp at double the buffering delay: a three-point ablation,
scored on anonymisation accuracy rather than conversion quality. DarkStream
likewise reports diminishing marginal return at its largest tested budget,
though a three-point ablation on a different objective is too sparse to compare
saturation locations with the estimate we obtain over 21 budgets.

StreamVC~\cite{streamvc2024} reports mobile operation without device, core or
thread details, limiting hardware-level reproducibility. A
survey~\cite{acsurvey2026} frames the space; streaming
anonymisation~\cite{streamvoiceanon2026, streamvoiceanonplus2026, e2eanon2024}
shares the constraint but not the accent objective; offline
FAC~\cite{zhao2021fac, accentron2022} and low-latency VC~\cite{llvc2023}
bracket the design space. Our contribution is orthogonal: we characterise an
axis these systems parameterise but do not study, and claim no quality
improvement over any of them.

\section{Method}

\subsection{A causal phone translator as the probe}
\label{sec:method-translator}

Training a full FAC pipeline per lookahead is prohibitive. We instead isolate
a phonetic-normalization component directly relevant to the research question;
future-context needs in acoustic generation and prosody may differ. L2-ARCTIC~\cite{l2arctic2018}
provides, per utterance, both the canonical G2P/lexicon-derived phone sequence
(\texttt{g2p}) and the annotated realized phone sequence (\texttt{ipa}). We operationalize the phonetic-normalization component of accent conversion as
\begin{center}
\emph{non-native audio} $\rightarrow$ \emph{canonical phone sequence},
\end{center}
a CTC head over a frozen causal encoder. This provides a controlled supervised proxy for the
phonetic-normalization stage, and swapping the target tensor from
\texttt{g2p} to \texttt{ipa} yields a more tightly matched architectural
control, differing in \emph{one tensor}, than an AC-versus-VC comparison,
though the two targets still differ in label entropy, sequence length and
annotation noise (\S\ref{sec:rq3}).

\subsection{Making the encoder causal}
\label{sec:causal}

Masking self-attention in wav2vec2/WavLM-base~\cite{wavlm2022, wav2vec2} does
\emph{not} produce a causal encoder. Two leaks remain: the positional
convolution (\texttt{pos\_conv\_embed}, depthwise, kernel 128, symmetric
padding) admits 1.28\,s of future at a 20\,ms frame rate; and the
feature-encoder GroupNorm normalises each channel over the entire utterance,
making every output frame depend on every input frame.

We verify causality by truncation: delete audio after frame $t$ and check
whether any earlier frame moved (Table~\ref{tab:causal}). Note the third row:
patching GroupNorm alone makes matters \emph{worse}. Removing one leakage path
does not monotonically reduce truncation sensitivity, because the remaining
mechanisms interact; a partial causality fix is not a partial improvement.

\begin{table}[t]
\centering\small
\caption{Truncation test on \texttt{wavlm-base-plus}. Relative $L_2$ change in
earlier frames after deleting later audio.}
\label{tab:causal}
\begin{tabular}{lrc}
\toprule
configuration & relative $L_2$ & causal? \\
\midrule
attention mask only        & $1.14\times10^{-2}$ & no \\
\quad + causal positional conv & $6.00\times10^{-3}$ & no \\
\quad + cumulative GroupNorm   & $2.60\times10^{-2}$ & no \\
\textbf{both patches}      & $\mathbf{4.58\times10^{-6}}$ & \textbf{yes} \\
\bottomrule
\end{tabular}
\end{table}

The three leak magnitudes are stable across library versions and reproduce
exactly. The patched row is not: at $10^{-6}$ it sits at float32 accumulation
noise, and moves with the \texttt{transformers} release (an earlier version
gave $6.14\times10^{-6}$). Both values are four orders of magnitude below the
$10^{-4}$ threshold, so the verdict is unaffected, but the row should be
read as ``indistinguishable from causal at float32 precision'' rather than as
a reproducible constant.

\subsection{Lookahead is quantised}
\label{sec:quant}

Lookahead is realized as $N_L=\lceil L/h \rceil$ frames at a frame hop
$h=20$\,ms (equivalently, a 50\,Hz frame rate).
A knee narrower than 20\,ms is not merely unmeasured but
\emph{unrepresentable}, and sampling finer than $h$ silently creates duplicate
conditions that reweight any fit. Lookahead is therefore quantized in 20\,ms increments: we sample every
increment through 200\,ms and a subset of quantized budgets above it, and
assert zero collisions in $t_{\mathrm{alg}}$ across all conditions before
fitting.

\section{Experimental setup}

Frozen causal WavLM-base-plus, CTC phone head, 1200 steps, batch 8, chunk
40\,ms, 100-frame lookback, speaker-disjoint test split of 400 utterances.
Two sweeps: a 7-lookahead $\times$ 2-target $\times$ 3-seed sweep (42 runs)
and a 16-lookahead $\times$ 2-seed dense sweep, run on \emph{both} target arms
(64 runs), later augmented on the canonical-phone arm with five budgets (220, 260,
300, 340, 360\,ms) to resolve the diminishing-return region, all on an NVIDIA
T4. Compute measurements use an Apple M4
(10 CPU cores: 4 performance, 6 efficiency; 16\,GB; macOS 25.5) and an
ARM64 Linux host (aarch64, 4 logical cores, 3.8\,GB, Linux 6.8,
scipy-openblas 0.3.29; the platform does not expose a CPU model string), CUDA-event or \texttt{perf\_counter\_ns} timed, 28--50 repetitions
with three warm-up iterations discarded.

\noindent\textbf{Repeatability floor.} A conventional multi-seed design does
not isolate fixed-seed run-to-run nondeterminism: pairing within seed cancels
seed effects but leaves this residual, which is consistent with nondeterministic GPU
kernels. We measure it directly, repeating four conditions
($L\in\{40,160,240,320\}$\,ms) four times each at \emph{identical seed and
configuration}, giving 12 degrees of freedom on test PER:
\begin{equation}
\sigma = 0.00146, \qquad 2\sigma = \mathbf{0.0029}\ \text{PER},
\label{eq:floor}
\end{equation}
with a bootstrap 95\% interval of $[0.0013, 0.0034]$ on $2\sigma$.

This supersedes an earlier estimate of $2\sigma=0.0044$ taken from six
\emph{accidental} repeats, which the present interval excludes; that estimate
was inflated by a single outlying pair. The correction matters because the
saturation onset in \S\ref{sec:rq1} is defined against this floor, and a
smaller floor makes smaller gains measurable. We also note the floor is not
constant across conditions: per-condition $\sigma$ spans $0.00064$ to
$0.00223$, a factor of $3.5$. A single global threshold is therefore an
approximation, and marginal decisions near it should be read as such.

\section{Results}

\subsection{Per-chunk compute depends only weakly on lookahead}
\label{sec:compute}

Across $L\in[0,640]$\,ms at chunk 40\,ms on the M4, \talg{} spans 40--680\,ms
($17\times$) while median per-chunk compute moves from 43.23\,ms to at most
44.06\,ms, a range of $-0.3\%$ to $+1.9\%$. On ARM64 the span is $0$ to
$+7.6\%$. The two terms of Eq.~\ref{eq:decomp} are therefore separately
actionable, which is the practical justification for reporting them
separately.

\textbf{Independently actionable is not the same as free.} At this
configuration $\tcmp{}\approx43$--44\,ms against a 40\,ms chunk, i.e.\
$\mathrm{RTF}=\tcmp/c\approx1.08>1$: the base encoder does not sustain real
time at 40\,ms chunks on this machine, whatever $L$ is. Eq.~\ref{eq:decomp}
describes the delay of a single chunk and must be read alongside the
steady-state throughput constraint
\begin{equation}
\mathrm{RTF} = \tcmp / c < 1,
\label{eq:rtf}
\end{equation}
which lookahead leaves untouched but chunk size and hardware do not. Increasing $L$ adds little per-chunk compute over the tested range;
being able to run at all is a separate constraint.

\subsection{Is the curve an optimization-rate curve?}
\label{sec:convergence}

Every condition elsewhere is trained for a fixed 1200 steps, so what is
measured directly is \emph{lookahead $\rightarrow$ performance after 1200
optimization steps}. That equals \emph{lookahead $\rightarrow$ attainable
performance} only if the conditions sit at comparable points in optimization.
If longer lookahead simply trained faster, part of the exchange rate would be
an optimization-rate difference rather than a context effect. We test this
rather than list it as a caveat.

Five representative budgets ($L\in\{0,40,160,240,640\}$\,ms) were trained for
6000 steps, five times the standard budget, with validation every 500
steps, giving a 12-point trace per condition (Table~\ref{tab:conv}).

\begin{table}[t]
\centering\small
\caption{Convergence check: validation PER against optimization step, single
seed. The ranking is preserved at all 12 checkpoints and the fitted exchange
rate is stable from step 1000 onward.}
\label{tab:conv}
\begin{tabular}{rrrrrr}
\toprule
step & $L{=}0$ & $40$ & $160$ & $240$ & $640$ \\
\midrule
500  & 0.5301 & 0.4375 & 0.3288 & 0.2946 & 0.2574 \\
1000 & 0.4715 & 0.3601 & 0.2588 & 0.2353 & 0.2012 \\
2000 & 0.4480 & 0.3392 & 0.2332 & 0.2054 & 0.1717 \\
3000 & 0.4340 & 0.3293 & 0.2131 & 0.1930 & 0.1622 \\
4000 & 0.4135 & 0.3152 & 0.1992 & 0.1873 & 0.1533 \\
5000 & 0.4092 & 0.3108 & 0.1962 & 0.1838 & 0.1473 \\
6000 & 0.4060 & 0.3100 & 0.1951 & 0.1822 & 0.1468 \\
\bottomrule
\end{tabular}
\end{table}

Three results. \textbf{Training largely flattens}: over the final 1500 steps
validation PER moves by only $0.0005$--$0.0045$ across the five conditions, the
two extremes ($L{=}0$ at $0.0041$, $L{=}640$ at $0.0045$) still drifting
slightly more than the middle three, so 6000 steps is near but not fully at
convergence. We deliberately do not test these against the repeatability floor
of Eq.~\ref{eq:floor}: that floor estimates fixed-seed variation of \emph{test}
PER under complete reruns, which is not the same object as a validation
checkpoint trajectory within a single run. \textbf{The ranking never reorders}: the ordering
$L{=}0 > 40 > 160 > 240 > 640$ holds at \textbf{12 of 12} checkpoints,
including the earliest at step 500. \textbf{The exchange rate is stable}:
fitted over $L\geq40$ it stays within $-0.0396$ to $-0.0461$ PER per doubling
at every checkpoint. Validation runs every 500 steps, so this run has no
checkpoint at the 1200-step budget used elsewhere; the nearest is step 1000,
whose fitted slope ($-0.0405$) agrees with the 6000-step value ($-0.0414$) to
within $0.0009$\,PER per doubling. The bracketing checkpoints agree
too ($-0.0461$ at 500, $-0.0397$ at 1500), so the budget used elsewhere sits in
a flat region of this curve rather than at a favourable point on it.

Improvement from step 1500 to 6000 is also roughly uniform across conditions
($-0.030$ to $-0.045$ PER) rather than concentrated at long lookahead, which is
the specific pattern a convergence-rate confound would produce. Absolute PER
does keep falling with longer training, so the fixed-budget numbers elsewhere
are a comparison at matched budget rather than converged performance. But
the \emph{relative} quantities this paper reports, the ranking and the exchange
rate, are not artefacts of stopping at 1200 steps. The check is single-seed
over five budgets and uses validation rather than test PER, so it bounds the
concern rather than eliminating it.

\subsection{RQ1: an exchange rate and a saturation onset, not a knee}
\label{sec:rq1}

\begin{figure}[t]
\centering
\includegraphics[width=\columnwidth]{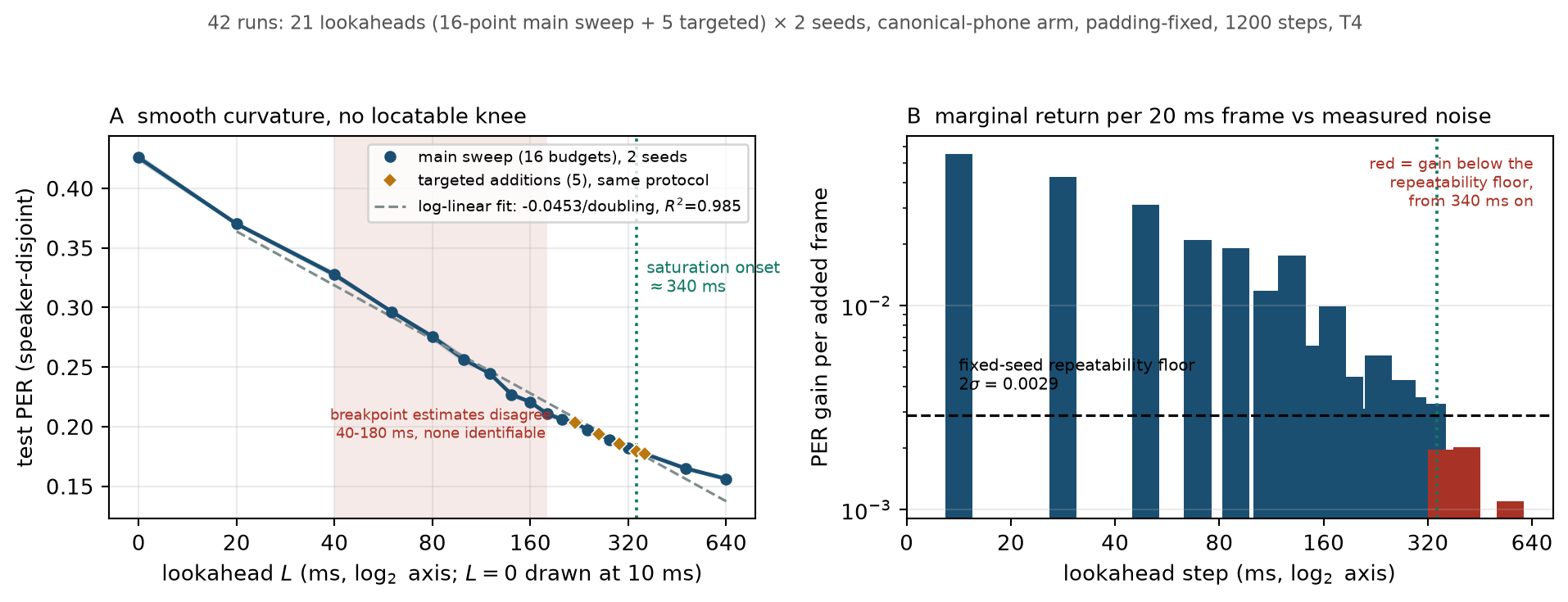}
\caption{Dense sweep, canonical-phone arm, 2 seeds: the 16-point main sweep
(circles) with the five targeted saturation-region additions (diamonds).
\textbf{Left:} smooth curvature; the shaded band spans the breakpoint estimates
produced by three defensible treatments of $L{=}0$, none identifiable.
\textbf{Right:} marginal return per added 20\,ms frame against the measured
$2\sigma$ floor; red bars are below it.}
\label{fig:dense}
\end{figure}

Canonical-phone-arm PER falls monotonically from $0.4256$ at $L{=}0$ to $0.1561$ at
$L{=}640$\,ms. Fitting $L\geq20$\,ms on $\log_2 L$ gives
\begin{equation}
\Delta\mathrm{PER} = -0.0452 \text{ per doubling},\quad R^2 = 0.983,
\label{eq:rate}
\end{equation}
over the 15 positive-lookahead points of the main sweep. The five budgets added
later to resolve the saturation region were sampled where the curve is
flattest, so we report the fit with and without them rather than silently
choosing one: including all 20 positive-lookahead conditions gives $-0.0453$
per doubling at $R^2=0.985$. Targeted sampling did not move the exchange
rate.

\textbf{There is curvature, and it is not localisable.} BIC prefers a
two-segment fit under all three axis treatments we tried
($\Delta\mathrm{BIC}=-31.0$, $-40.0$, $-46.5$ over all 21 budgets), which by
the usual thresholds~\cite{kassraftery1995} is strong evidence. But the
breakpoint lands at 40, 180 and 180\,ms respectively, and the bootstrap 90\%
intervals span 3.2, 2.6 and 3.2 octaves ($[40,360]$, $[60,360]$,
$[40,360]$\,ms). Twenty-one points did not rescue a knee: the five budgets
added in the region where a knee would have to lie sharpened the evidence for
curvature without moving the breakpoint. The reason is
mechanical and worth stating: on a $\log_2(L{+}1)$ axis the $L{=}0
\rightarrow 20$\,ms gap is 4.39 units while every other gap is ${\approx}1.0$,
so a piecewise fit can be strongly biased toward placing a breakpoint just
past that gap even when the underlying curve has no localised knee.

\textbf{What we report instead} is the lookahead beyond which marginal return
falls below the measured floor. Because the original grid was 20\,ms-spaced
only to 200\,ms, we added the five budgets 220, 260, 300, 340 and 360\,ms
under identical settings, making the range 200--360\,ms fully 20\,ms-spaced.
The quantity below is therefore a per-\emph{observed}-step gain, not an average
over wider sampled intervals.

Gains run $+0.056$ (0$\rightarrow$20\,ms), $+0.021$ (60$\rightarrow$80) and
$+0.0045$ (180$\rightarrow$200). Against the measured floor of $0.0029$
(Eq.~\ref{eq:floor}), every observed 20\,ms step remains above it out to
340\,ms, at $1.1\times$ (200$\rightarrow$220), $2.0$, $1.3$, $1.5$, $1.2$,
$1.1$ and $1.1$. The observed $340\rightarrow360$\,ms increment is the first to
fall below it, at $0.7\times$, and the average per-20\,ms gain over the two
longer intervals that follow stays below it as well ($0.7$ over
$360\rightarrow480$ and $0.4$ over $480\rightarrow640$). We therefore place
\textbf{saturation onset at ${\approx}340$\,ms}. The wording is deliberate:
above 360\,ms the grid is not 20\,ms spaced, so a single sub-interval could in
principle exceed the floor without lifting its interval average, and what we
can state is the first sustained transition rather than a proven upper bound.

\textbf{This figure moves with the floor, and we report the sensitivity rather
than a single number.} Recomputing the onset at each end of the floor's
bootstrap interval moves it from 300\,ms (at $2\sigma=0.0034$) to 480\,ms (at
$0.0013$). This span is a sensitivity range induced by uncertainty in the
floor, not a confidence interval on a fitted saturation parameter. Under
the superseded $0.0044$ estimate it would have been 240\,ms, so the earlier
figure was an artefact of an over-conservative floor, not of the curve. The
gains between 200 and 340\,ms sit at only $1.1$--$2.0\times$ the floor, so this
is a region where returns become marginal rather than a sharp cutoff. Unlike a
knee, though, the quantity depends on the floor rather than on an axis
choice, and the floor is now measured with 12 degrees of freedom.

\begin{table}[t]
\centering\small
\caption{Canonical-phone-arm PER against lookahead (mean of 2 seeds) and marginal
return per added 20\,ms frame, in units of the measured $2\sigma{=}0.0029$
floor (Eq.~\ref{eq:floor}). Below $1.0\times$, the gain from an additional
frame is smaller than the measured fixed-seed repeatability threshold. The grid is 20\,ms-spaced to 360\,ms; the final two rows
average over wider intervals.}
\label{tab:dense}
\begin{tabular}{rrrr}
\toprule
$L$ (ms) & PER & gain/frame & $\times$ floor \\
\midrule
0   & 0.4256 & --      & -- \\
20  & 0.3700 & 0.0556  & 19.2 \\
40  & 0.3275 & 0.0426  & 14.7 \\
60  & 0.2963 & 0.0312  & 10.8 \\
80  & 0.2754 & 0.0209  & 7.2 \\
100 & 0.2564 & 0.0190  & 6.6 \\
120 & 0.2446 & 0.0118  & 4.1 \\
140 & 0.2269 & 0.0176  & 6.1 \\
160 & 0.2206 & 0.0064  & 2.2 \\
180 & 0.2106 & 0.0099  & 3.4 \\
200 & 0.2062 & 0.0045  & 1.5 \\
220 & 0.2030 & 0.0031  & 1.1 \\
240 & 0.1973 & 0.0057  & 2.0 \\
260 & 0.1934 & 0.0039  & 1.3 \\
280 & 0.1891 & 0.0043  & 1.5 \\
300 & 0.1855 & 0.0036  & 1.2 \\
320 & 0.1823 & 0.0032  & 1.1 \\
340 & 0.1790 & 0.0033  & 1.1 \\
360 & 0.1770 & 0.0020  & \textbf{0.7} \\
480 & 0.1649 & 0.0020  & \textbf{0.7} \\
640 & 0.1561 & 0.0011  & \textbf{0.4} \\
\bottomrule
\end{tabular}
\end{table}

\textbf{The cost of a 40\,ms budget.} PER at $L{=}40$\,ms is $0.3275$; at
340\,ms it is $0.1790$. \textbf{Relative to the 40\,ms condition, increasing
lookahead to the saturation onset reduces PER by a further 45.3\%}, and to
640\,ms by 52.3\%. In absolute terms, of the $0.2466$ PER separating $L{=}0$
from $340$\,ms, a 40\,ms budget has captured $0.0981$, or $39.8\%$.
\textbf{For WavLM base+, then, 40\,ms lies well before the observed
diminishing-return region.} We stop at that scoped statement rather than the
general claim that current budgets are under-provisioned: \S\ref{sec:encoder}
exhibits a backbone on which the same extra context buys almost nothing.

\subsection{The exchange rate does not transfer across encoders}
\label{sec:encoder}

Every number above is measured over one frozen backbone, so the obvious
question is whether the exchange rate describes speech or describes WavLM. We
repeated the sweep on a second causalised encoder, wav2vec 2.0
base~\cite{wav2vec2}, holding the corpus, split, head, optimiser, step budget,
seed, chunk, lookback and matched lookahead grid fixed. The pretrained
backbone and the selected phonetic tap layer both differ, for reasons set out
below. The matched grid is $L\in\{0,20,40,80,160,320,640\}$\,ms, a subset of the main
sweep; fitted over this reduced grid the WavLM slope is $-0.0446$ rather than
the $-0.0452$ of Eq.~\ref{eq:rate}, which is why Table~\ref{tab:encoder}
differs slightly from \S\ref{sec:rq1}. Both encoders are causalised by the same
two patches and both pass the same truncation-based causality test.

\textbf{The layer must be matched by function, not by index.} Tapping
wav2vec 2.0 at layer 9, WavLM's phonetic layer, produces a degenerate
run: PER rises from $0.772$ at $L{=}0$ to $0.928$ and the training loss is
still falling steeply at step 1200. Probing the stack at $L{=}160$\,ms with
everything else fixed shows why (PER by layer: $0.402$ at 2, $0.411$ at 3,
$0.437$ at 4, $0.586$ at 6, $0.880$ at 8, $0.928$ at 9, $0.971$ at 10).
Decodability falls monotonically with depth: this encoder carries phones low
in the stack, and layer 9 is seven layers past its usable representation.
Matching two encoders by layer index is not matching them.

\textbf{How each layer was selected, and whether the choice drives the
result.} The two procedures are not symmetric and we state them plainly.
WavLM's layer 9 was fixed in advance from prior practice, before any lookahead
data existed, and was never re-selected. wav2vec 2.0's layer was chosen by the
probe above, which runs at $L{=}160$\,ms, inside the sweep it is later used
to interpret, so layer and lookahead sensitivity rest on partly overlapping
evidence. The concern this raises is that a layer picked mid-curve might
flatter or flatten the curve it is picked from. It does not here: re-selecting
on PER at $L{=}0$ alone, which is the endpoint the relative gain is measured
\emph{from} rather than a point on the response, returns the same layer
($0.4359$ at 2, $0.4590$ at 4, $0.5735$ at 6, $0.6940$ at 8). The comparison
below is therefore insensitive to which of the two criteria is used, though it
would be cleaner still to fix both layers by a pre-specified rule.

\begin{table}[t]
\centering\footnotesize
\setlength{\tabcolsep}{3.5pt}
\caption{Same sweep, second encoder, each tapped at its selected phonetic
layer, given in parentheses (\S\ref{sec:encoder}). Slope is PER per doubling
of lookahead, fitted over the matched grid. The two start with similar PER at
$L{=}0$ but exhibit markedly different lookahead responses.}
\label{tab:encoder}
\begin{tabular}{@{}lrrrr@{}}
\toprule
encoder & $L{=}0$ & $L{=}640$ & rel.\ gain & slope \\
\midrule
WavLM base+ (9)      & 0.4256 & 0.1561 & $+63.3\%$ & $-0.0446$ \\
wav2vec 2.0 base (2) & 0.4359 & 0.4189 & $+3.9\%$  & $-0.0015$ \\
\quad seed 7         & 0.4376 & 0.4265 & $+2.5\%$  & -- \\
\bottomrule
\end{tabular}
\end{table}

\textbf{Direction replicates; magnitude does not.} At the selected layer 2,
wav2vec 2.0 starts within $0.011$ PER of WavLM ($0.4359$ against $0.4256$) and
then barely moves: $3.9\%$ relative gain against $63.3\%$, and $-0.0015$ PER
per doubling against $-0.0446$. The log-linear fit that gives $R^2=0.989$ on
WavLM gives $R^2=0.099$ here, and the curve bottoms out at $L{=}160$\,ms
before rising again. The endpoint gain nonetheless exceeds the fixed-seed repeatability floor and
is reproduced at a second training seed.

\textbf{A second seed reproduces the weak, non-monotonic response.} The
comparison carries a headline claim, so we replicated it at a second training
seed on five budgets, including the 340\,ms onset that the first grid did not
sample. Seed 7 lands within $0.008$ PER of seed 1337 at every shared budget
($0.4376$/$0.4359$ at $L{=}0$, $0.4219$/$0.4169$ at 40, $0.4043$/$0.4004$ at
160, $0.4265$/$0.4189$ at 640; seed 7 gives $0.4155$ at 340, where seed 1337
sampled 320 and gave $0.4028$). Both curves reach their minimum at the same
$L{=}160$\,ms and both rise again by 640\,ms, so the non-monotonicity is a
reproducible feature of this encoder rather than one seed's noise. The endpoint
gain is $+2.5\%$ against $+3.9\%$: the effect is small in both seeds, with the
same non-monotonic pattern.

\textbf{Nor is it an artefact of the training budget.} A second seed cannot
rule out an optimisation effect the two seeds share: perhaps wav2vec 2.0's
lookahead conditions simply separate later. We therefore give this encoder the
same convergence check WavLM receives in \S\ref{sec:convergence}, at
$L\in\{0,160,640\}$\,ms to 6000 steps. Every condition improves ($0.4359
\rightarrow 0.3782$, $0.4004 \rightarrow 0.3361$, $0.4189 \rightarrow 0.3714$),
but they improve together, and the three-point ordering is unchanged: the
minimum remains at $L{=}160$\,ms and $L{=}640$ remains worse than it. Three
budgets test that ordering, not the full seven-point curve. The endpoint gain does not
grow with training; it \emph{shrinks}, from $+3.9\%$ to $+1.8\%$, while WavLM
at the same 6000 steps gains $+65.8\%$ on test PER
($0.4135\rightarrow0.1414$). Both encoder figures are test PER and so are
comparable to each other; Table~\ref{tab:conv} reports \emph{validation}
PER at checkpoints, on which the corresponding WavLM gain is $+63.8\%$. Five times the budget widens the gap
rather than closing it.

\textbf{This is not an artefact of tapping a shallow layer.} Layer 2 has had
substantially less contextual mixing than deeper layers, so the natural
objection is that there was less context to withhold and that sensitivity
would recover deeper in the stack. We do not observe that recovery. Relative gain from $L{=}0$ to $640$\,ms is $+3.9\%$ at layer 2,
$+5.4\%$ at 4, $+5.2\%$ at 6 and $-14.1\%$ at 8: flat across every layer
where the encoder can still decode phones, then negative. We looked for the
trade-off and did not find it.

Two encoders with similar zero-lookahead PER therefore differ by more than an
order of magnitude in endpoint relative gain, a statement that holds for
both wav2vec 2.0 seeds ($+2.5\%$ and $+3.9\%$ against $+63.3\%$). \textbf{The measured $-0.045$ PER per doubling is specific to the WavLM
base+ configuration tested here, and should be read as one encoder's operating
curve rather than as a fact about how much future context English phones
require.} The swap rules out treating the
measured WavLM exchange rate as a backbone-independent law, and it also shows that the detailed
shape need not carry over: WavLM's smooth diminishing-return curve has no
counterpart in wav2vec 2.0's weak, non-monotonic one. We do not run the
breakpoint and axis-perturbation analysis of \S\ref{sec:rq1} on a curve that
is not monotone, so we make no knee claim about it either way. Every positive
quantity here, the exchange rate, the saturation onset and the cost attributed
to a 40\,ms budget, should therefore be re-measured on whatever backbone a
system actually deploys. Whether the gap traces to pretraining scale (960\,h against
94\,k\,h), to WavLM's denoising and speaker-conditioned objectives, or to
something else is not something a two-encoder comparison can decide.

\subsection{RQ2: the pre-specified manner grouping does not predict lookahead benefit}
\label{sec:rq2}

We fixed this prediction in code before the hypothesis outputs it is tested on
were generated. The grouping, and the rationale for it, sit in
\texttt{eval/phoneme\_analysis.py} at commit \texttt{c5066dc} of the public
repository (2 Aug 2026),\footnote{\url{https://github.com/Dipeshtripathi13/streaming-fac-lookahead/commit/c5066dc}}
seven days before the hypothesis dumps were committed (\texttt{b66d0a5}, 9 Aug
2026). We are precise about what this does and does not establish. It is not a
registered pre-registration, and we do not call it one: git author and
committer dates are set by the
committing machine and history can be rewritten, so the chronology is a claim
about our repository rather than third-party attestation. What it does give a
reader is the \emph{content} of the prediction, verbatim and inspectable,
including the class assignment and the reasoning we offered for it at the
time. The current public history is consistent with the prediction preceding
the outputs it is tested on, but consistency is the most that can be claimed:
this is not immutable third-party timestamping. The prediction was
that vowels and approximants break first while stops, fricatives, affricates
and nasals would survive short lookahead. The reasoning was that vocalic
identity is carried by formant movement across a syllable nucleus that is tens
to hundreds of milliseconds long. Peterson and Lehiste measured English
syllable nuclei at roughly $80$--$250$\,ms \cite{petersonlehiste1960}, a range
consistent with the vowel durations later reported over 139
talkers \cite{hillenbrand1995}. The second half of the reasoning was that this
movement is criterial rather
than incidental, since even nominal monophthongs are identified better from a
trajectory than from a steady-state slice \cite{nearey1986}, with glides and
diphthongs differing from vowels in rate of formant change rather than in
kind \cite{lehistepeterson1961}. Stops, fricatives and affricates were placed
in the comparison group because their defining cues are comparatively
localised: stop place is signalled by brief formant transitions to a
locus \cite{delattre1955} and is recoverable from a short-time spectrum at the
release \cite{stevensblumstein1978}, so a narrow window should suffice. Nasals
were assigned to the same group under the same short-context prediction, but
the acoustic argument above is strongest for the obstruent classes and we do
not claim it extends cleanly to nasals. We record this asymmetry as it stood
when it was specified rather than reconstructing a stronger rationale after the
grouping failed. Nasals in fact gain the most of any class
(Table~\ref{tab:h2}). Testing this on 42{,}255 unique reference-phone tokens evaluated across seven
lookahead conditions (295{,}785 phone--condition observations), with each
substitution or deletion charged to the class of the \emph{reference} phone:

\begin{table}[t]
\centering\small
\caption{Relative error-rate reduction, $L{=}0\rightarrow640$\,ms. B =
pre-specified as breaking first, S = as surviving. Intervals are
percentile bootstrap over the six test speakers, not over phone
tokens. The predicted grouping does not order the data.}
\label{tab:h2}
\begin{tabular}{llrcr}
\toprule
& class & rel.\ gain & 95\% CI & ref.\ phones \\
\midrule
S & nasal        & 0.716 & [0.668, 0.779] & 4\,020 \\
B & approximant  & 0.700 & [0.628, 0.774] & 4\,575 \\
S & fricative    & 0.687 & [0.608, 0.774] & 7\,659 \\
B & vowel (mono) & 0.673 & [0.595, 0.767] & 13\,008 \\
B & vowel (diph) & 0.654 & [0.577, 0.758] & 4\,824 \\
S & stop         & 0.615 & [0.550, 0.689] & 7\,071 \\
S & affricate    & 0.525 & [0.397, 0.633] & 1\,098 \\
\bottomrule
\end{tabular}
\end{table}

Group means differ in the predicted direction ($0.676$ vs $0.636$), but that is
the weakest available reading and four stronger checks fail. The effect size
is $0.66$: the between-group difference ($0.040$) is smaller than the pooled SD
across classes ($0.060$). The surviving group's \emph{internal} spread is
$0.190$, which is $4.7\times$ the between-group difference. And 5 of 12 pairwise
orderings are violated, with nasals out-gaining all three breaks-first classes.

\textbf{Under speaker-level resampling the difference is not distinguishable
from zero.} The 42{,}255 tokens per condition are not independent: they are
nested in six speakers, and the claim at issue is about accented speech, for
which the independent replicate is a talker rather than a phone. Resampling
speakers rather than tokens (2000 draws, Table~\ref{tab:h2}) puts the
between-group difference at $+0.040$ with a 95\% interval of
$[-0.010, +0.101]$, which \textbf{includes zero}. Every individual class gain
remains large and clearly non-zero, with the intervals in Table~\ref{tab:h2}
sitting between $0.40$ and $0.78$, so every class shows a substantial positive
gain;
what fails to separate from zero is the \emph{grouping}. Token-level intervals
would have been roughly an order of magnitude narrower and would have declared
this difference significant, which is the error the clustering avoids. The same
procedure applied to RQ3 (Sec.~\ref{sec:rq3}) resolves the larger interaction
there, showing that the estimator is not uniformly uninformative at six
speakers, though that does not by itself establish power for an effect this
small.
A cluster bootstrap over six clusters leans on asymptotics that six clusters do
not supply, so we add the non-asymptotic companion: recomputing the difference
with each speaker removed in turn gives $+0.0217$ to $+0.0592$ (pooled
$+0.0401$). No single talker drives the estimate, since the sign is stable
across all six drops, but the entire leave-one-out range also sits inside an
interval that contains zero, so the verdict does not change.

\textbf{The pattern does not hold within L1 either, but that split cannot carry
weight.} Splitting by native language, the ratio of group gains straddles
unity: Vietnamese $1.23$, Korean $1.19$, Arabic $1.08$, Spanish $1.02$,
Hindi $0.99$, Chinese $0.92$; requiring both the gain ratio and the mean slope
to move in the predicted direction, only 3 of 6 qualify (Spanish clears the
gain criterion but not the slope one). The reversals show that the pooled
ordering is not consistent across the six held-out speakers, each of whom
carries a distinct L1 label.
The deeper limitation is that in the speaker-disjoint test split \emph{each L1
is represented by exactly one speaker} (ABA, LXC, SVBI, HJK, EBVS, PNV), so L1
and talker are perfectly confounded: this table cannot separate a language
effect from an individual one, and every ``by-L1'' row is equally readable as a
single speaker's idiosyncrasy. We report it as a consistency check on the
pooled result, and not as evidence about native language.

\textbf{H2 is not supported.} The finding is not that lookahead fails to help
vowels, since every class improves 52--72\% relative. The finding is that the
pre-specified manner grouping does not reliably order lookahead benefit.

\textbf{Reweighting each error by a proxy for its acoustic cost does not rescue
it.} PER charges every error exactly $1.0$, so the natural objection is that
the grouping is sound and PER simply mis-weights it: a substituted vowel and a
substituted stop cannot sound equally wrong. We test that directly.

Each utterance's canonical phone string is synthesised with a single fixed
voice and force-aligned to its own synthesis using an espeak-IPA CTC model,
giving a time span per reference phone. The hypothesis string is synthesised
with the same voice and DTW-aligned to the reference, and the spectral
distortion inside each reference phone's own span is charged to that phone's
class. Localisation matters here: a VITS-class synthesiser is globally coupled,
so changing one phone perturbs the whole utterance and a whole-utterance
distortion cannot be attributed to a single phone. The per-phone span from
forced alignment is what makes the measurement local at all.

Synthesis must also be deterministic. Piper defaults to
$\mathrm{noise\_scale}=0.667$ and $\mathrm{noise\_w}=0.8$, under which the same
phone string renders differently on each call: self-distortion is $244.8$
against $277.6$ for a genuine one-phone change, so roughly 88\% of an apparent
``cost of an error'' would be synthesis noise. Both terms are zeroed, giving
bitwise-identical renderings, and the analysis refuses to run otherwise.

Two sanity checks support the measure before it is used, and the verdict is suppressed if
validation fails: phones the sequence metric scores as incorrect carry
$1.72\times$ the distortion of correct ones ($86.8$ versus $50.5$), and mean
distortion falls monotonically with lookahead ($71.4$ to $46.9$, $-34\%$).

\begin{table}[t]
\centering\small
\caption{H2 under acoustic weighting: relative reduction in per-phone
distortion, $L{=}0\rightarrow640$\,ms, 40 utterances, 1451 reference phones per
condition. B = pre-specified as breaking first, S = as surviving. The
sequence-metric column is computed on the same utterances, so the two differ
only in weighting.}
\label{tab:h2audio}
\begin{tabular}{llrrr}
\toprule
& class & acoustic & sequence & phones \\
\midrule
B & approximant  & 0.386 & 0.825 & 153 \\
B & vowel (mono) & 0.379 & 0.712 & 448 \\
S & nasal        & 0.376 & 0.784 & 128 \\
S & fricative    & 0.372 & 0.745 & 272 \\
B & vowel (diph) & 0.321 & 0.667 & 166 \\
S & stop         & 0.305 & 0.663 & 240 \\
S & affricate    & 0.257 & 0.526 & 44 \\
\midrule
\multicolumn{2}{l}{effect size (need $\geq1.0$)} & 0.756 & 0.607 & \\
\multicolumn{2}{l}{ordering violations} & 2/12 & 4/12 & \\
\bottomrule
\end{tabular}
\end{table}

The verdict is unchanged (Table~\ref{tab:h2audio}). Acoustic weighting does move
in H2's favour, with effect size $0.607 \rightarrow 0.756$ and ordering
violations $4/12 \rightarrow 2/12$ against the sequence metric on the same
utterances, but not far enough to clear the pre-specified threshold of $1.0$, and the
failure has the same shape as before: the ``survives'' group's internal spread
($0.120$) is $3.5\times$ the difference between the groups ($0.034$), and a
nasal again out-gains a diphthong. So this particular equal-cost objection is not supported by the synthesized
distortion analysis; it does not exclude weightings this proxy cannot see,
notably trajectory errors at correctly identified phones.

One explanation does remain open, and it is not the one this test closes. Both
signals here are TTS renderings of phone strings, so the synthesiser produces
canonical formant trajectories for whatever string it is given. This measures
the cost of getting a phone's \emph{identity} wrong; it says nothing about a
wrong trajectory for a phone whose identity is right. That still needs real
converted audio against a native rendition (\S\ref{sec:remaining}). The sample
is also far smaller than the sequence-level test, at 1451 unique reference
phones per acoustic condition against 42{,}255 per sequence condition, and
is weighted accordingly.

\subsection{RQ3: canonical-phone prediction benefits more from lookahead than realized-phone transcription}
\label{sec:rq3}

Identical architecture, capacity, data order, seed and step count; the two arms
differ only in the target tensor. Endpoint gain $L{=}0\rightarrow640$\,ms is
$-0.2695$ (63.2\% relative) for canonical-phone prediction against $-0.1893$
(42.8\%) for realized-phone transcription, a paired difference of $+0.0802$
across the three seeds ($\mathrm{sd}=0.0035$, $t(2)=39.7$, $p=6.3\times
10^{-4}$, 95\% CI $[+0.0715, +0.0889]$). With three seeds the interval is wide
in principle and narrow here only because the seed-to-seed spread is small
relative to the effect.

\textbf{The dense grid replicates this, and sharpens it.} Running the full
16-lookahead $\times$ 2-seed sweep on the transcription arm as well puts both
arms on the same dense grid (Table~\ref{tab:h3dense}). The endpoint gains
reproduce the 7-point result almost exactly, at 63.3\% for canonical-phone
prediction against
43.5\% for transcription, against 63.2\% and 42.8\% before, in an
independent set of training runs on a denser grid, though on the same corpus
and test split. The exchange rates separate cleanly:
\begin{center}
canonical-phone $-0.0452$ vs transcription $-0.0292$ PER per doubling,
\end{center}
$R^2 = 0.983$ and $0.984$ respectively, so \textbf{canonical-phone prediction
buys $\mathbf{1.55\times}$ as much per doubling of lookahead}.

The effect is clearer in the between-arm gap than in the absolute levels. At
$L{=}0$ the two arms have similar PER ($0.4256$ vs $0.4427$, a gap of
$0.0171$); by
$L{=}640$\,ms the gap is $0.0939$, \textbf{5.5$\times$ wider}. It widens in
13 of 15 adjacent steps, and the transcription arm is worse at 16 of 16
lookaheads, every one by more than the $0.0029$ floor.

The arms differ in their target tensor, which carries more than the task: label
entropy, sequence length and annotation noise move with it. We therefore repeat
the test within a single canonical-phone model, holding the target
representation and the model fixed; the two position subsets can of course
still differ in composition and baseline difficulty, which is what the controls
below address.

\textbf{Defining a canonical-deviation position.} The \texttt{g2p} and
\texttt{ipa} strings are not positionally aligned and differ by substitutions,
deletions and insertions, so a position-$i$ comparison is not available. We
align them with Levenshtein backtrace under unit substitution, insertion and
deletion costs, and index every quantity by the \emph{canonical}
(\texttt{g2p}) sequence. A position is a canonical-deviation position when its
aligned operation is a substitution or a deletion; an insertion in the
\texttt{ipa} stream consumes no canonical position and is skipped. Model errors
are charged to canonical positions by the same rule, aligning \texttt{g2p}
against the CTC hypothesis, so that deviation status and error status index the
same sequence. Where ties occur the backtrace prefers substitution over
deletion over insertion, making the mapping deterministic. One consequence
belongs with the result: because everything is indexed to canonical positions,
realized-phone insertions are excluded from this analysis, so it covers the
substitution and deletion deviations rather than every way the two strings can
differ. This is the
convention used throughout the paper, including the manner-class analysis of
\S\ref{sec:rq2}.

Splitting canonical positions this way, the exchange rate is $-0.0520$ PER
per doubling at canonical-deviation positions against $-0.0394$ at matching ones,
a factor of $\mathbf{1.32}$ from the same model on the same utterances. That
converges with the $1.55\times$ between arms. One caveat belongs with it: in
\emph{relative} terms the ordering reverses ($51\%$ against $71\%$), because
canonical-deviation positions start far harder ($0.590$ against $0.354$) and the
gap between the two widens with lookahead. Absolute PER decreases faster at canonical-deviation positions, although these
positions begin substantially harder and show a smaller relative reduction.

\textbf{The interaction survives two controls.} Those positions are not a
random subset: they differ in baseline difficulty, phone composition and
distribution over speakers. Treating 42{,}255 phone tokens nested in six
speakers as independent would substantially overstate precision by ignoring
within-speaker dependence, so we bootstrap over
\emph{speakers}: the slope difference is $-0.0127$ with a 95\% CI of
$[-0.0211, -0.0069]$, excluding zero, and deviation positions are steeper in
2000 of 2000 resamples. Leave-one-speaker-out agrees and is not asymptotic:
dropping each talker in turn gives $-0.0152$ to $-0.0095$, negative in all six
cases and never approaching zero. The result is also insensitive to how
ambiguous alignments are resolved: re-running with the backtrace preferring
deletion over substitution moves the slope difference from $-0.0127$ to
$-0.0131$ (ratio $1.32$ to $1.33$, CI $[-0.0218, -0.0071]$, still 26 of 35
phones in the same direction), so a deterministic tie rule is not doing the
work. Recomputing the difference \emph{within each reference
phone} and pooling gives $-0.0098$, steeper in 26 of 35 phones, so phone
composition accounts for roughly a quarter of the raw gap but not the effect.
We report this as an association under matched conditions, not as evidence
that \texttt{g2p}$\neq$\texttt{ipa} positions are exclusively where accent
resides: such positions also include pronunciation variants, reductions and
annotation error.

One secondary point falls out: neither arm yields a locatable knee
(breakpoints move to $[40, 240, 160]$\,ms across axis treatments for
transcription, against $[40, 180, 180]$ for canonical-phone prediction), so
\S\ref{sec:rq1}'s structural conclusion is not an artefact of the
canonical-phone arm. We do not compare saturation onsets between the arms: the five budgets
added over 200--360\,ms to locate it were run on the canonical-phone arm only, so
the transcription arm lacks the resolution the comparison would need. The
transcription arm's own curve is just as log-linear, with a shallower slope.

\begin{table}[t]
\centering\small
\caption{Both arms on the dense grid, mean of 2 seeds. The gap is the
transcription arm's PER minus the canonical-phone arm's: near zero at $L{=}0$ and
substantially wider at large lookahead; the full
16-point curve widens in 13 of 15 adjacent steps rather than monotonically.}
\label{tab:h3dense}
\begin{tabular}{rrrr}
\toprule
$L$ (ms) & canonical & transcription & gap \\
\midrule
0   & 0.4256 & 0.4427 & $+$0.0171 \\
20  & 0.3700 & 0.3896 & $+$0.0196 \\
40  & 0.3275 & 0.3600 & $+$0.0325 \\
80  & 0.2754 & 0.3271 & $+$0.0517 \\
160 & 0.2206 & 0.2908 & $+$0.0702 \\
240 & 0.1973 & 0.2755 & $+$0.0782 \\
320 & 0.1823 & 0.2666 & $+$0.0843 \\
640 & 0.1561 & 0.2501 & $+$0.0939 \\
\midrule
\multicolumn{2}{l}{exchange rate (PER/doubling)} & & \\
\multicolumn{1}{r}{canonical} & $-0.0452$ & \multicolumn{2}{l}{$R^2=0.983$} \\
\multicolumn{1}{r}{transcription} & $-0.0292$ & \multicolumn{2}{l}{$R^2=0.984$} \\
\bottomrule
\end{tabular}
\end{table}

A complementary within-run measure is the \emph{preference margin}, PER
against the other arm's labels minus PER against its own. It grows
monotonically in 3/3 seeds for the canonical-phone arm ($+0.032$ at $L{=}0$ to $+0.099$ at 640\,ms; 18/18
adjacent step $\times$ seed comparisons positive) while the transcription
control is 0/3 monotone and drifts \emph{down} ($-0.0103$). Building the claim
on a difference rather than a level turned out to matter
(\S\ref{sec:lessons}).

\subsection{\texorpdfstring{\tbuf{}}{t\_buf}: jitter measured, I/O not}

\tbuf{} splits into a jitter term and an I/O term. The first is measured; the
second resisted three separate attempts, and we report that rather than
substitute a number.

\textbf{On the M4 test platform, measured jitter is negligible relative to the
other latency terms.} Two independent 30\,s duplex runs on the M4 at
40\,ms blocks give required jitter buffers of $0.14$ and $0.08$\,ms, p99
callback lateness ${\approx}0.06$\,ms, zero over- or underruns, and clock drift
below $1.3\times10^{-4}$\%. On this platform the jitter safety margin
contributes nothing meaningful to the budget.

\textbf{The I/O term is unmeasured, and the reason is instructive.} An acoustic
loopback (emit a chirp, record it, cross-correlate) failed on every
attempt, with all 20 repetitions rejected at correlation $0.042$--$0.046$
against a $0.20$ threshold. The diagnosis is not weak signal: captured level is
\emph{invariant} to output amplitude (peak $0.00505$ at amplitude $0.50$ versus
$0.00468$ at $0.95$), so nearly doubling the output changed the captured signal
by nothing. That behaviour is consistent with platform echo cancellation, which scales
with its own reference and therefore cannot be defeated by a louder probe.

The driver-reported figure is not a substitute. Its excess over the requested
block is \emph{identically} $201.69$\,ms at both 10 and 20\,ms blocks before
roughly doubling at 40\,ms, which strongly suggests the reported quantity
includes queueing rather than isolated converter delay: a quantity that is
invariant to a doubling of the block size is not measuring the block.

A digital loopback through a virtual audio device, where the signal never
becomes sound and echo cancellation cannot reach it, also fails, for a
different and more interesting reason. The path works mechanically, but the returned signal
peaks near $0.014$; lowering the detection threshold until repetitions pass
yields p50 $206$\,ms, p90 $491$\,ms, $\sigma=117$\,ms. A distribution whose p90
is $2.4\times$ its p50, on a signal this weak and with this much threshold
dependence, is not consistent with a stable measurement of converter latency.
We therefore reject
these measurements as threshold-dependent and not representative of converter
latency: what the procedure records is that a detection threshold was lowered
until the tool produced output.
Such a device would also measure its own buffering rather than a converter.
Closing this term needs a wired loopback through real converters, or a platform
without echo cancellation in the path.

\section{Measurement audits and failure modes}
\label{sec:lessons}

\textbf{A padding bug rewrote the curve's shape.} A masked block handed a
zero-padded hidden-state tensor to a depthwise convolution and feed-forward
that do not respect the key-padding mask. The correction was not a constant
offset: it grows with lookahead, from $-0.014$\,PER at $L{=}0$ to $-0.086$
at 320\,ms, $16.4\times$ the noise floor. The buggy curve therefore
\emph{understated} the benefit of lookahead, biasing the central quantity of
RQ1. A constant offset would have cancelled in every within-run comparison;
this did not. Every number reported in this paper was regenerated after the
fix.

\textbf{A forced one-breakpoint estimator returns a breakpoint even when no localised knee
exists.} $\Delta$BIC cannot distinguish ``there is a knee'' from ``piecewise
fits a curve better than a line''. Identifiability has to be tested by
perturbing the axis and bootstrapping the location, not inferred from
$\Delta$BIC alone. Our synthetic check reproduces the artefact exactly: on a
curve that is log-linear for $L\geq20$ with $L{=}0$ off the extrapolation,
including $L{=}0$ yields $\Delta\mathrm{BIC}=-39$ and a confident ``knee at
40\,ms'', while dropping it yields $+5$ and no knee at all. An earlier
maximum-distance-to-chord estimator reported ``knee at 160\,ms, bootstrap 95\%
CI $[160,160]$'' on this data, a tight interval around a plausible value,
tight precisely \emph{because} the curve is smooth and every resample of a
log-linear curve is also log-linear.

\textbf{An analysis that buckets unmatched symbols into ``other'' will produce
confident output on the wrong alphabet.} Our phoneme-class map was keyed on
ARPAbet; the sweep emits IPA. Applying one to the other sent 57\% of reference
tokens, including \emph{every} vowel and \textipa{/\*r/}, to ``other'',
and still printed per-class slopes, an H2 verdict and a by-L1 table. Nothing
errored. The guard is to assert coverage rather than infer it from the absence
of an exception, which the analysis now does.

A fourth attempt, a TTS-counterfactual substitute for forced alignment, was
built and rejected before producing any reported number; it is documented in
the repository.

\section{Limitations}
\label{sec:remaining}

\textbf{Every quality result here is phone-level, not perceptual}, and this is
a phone-translation probe rather than an end-to-end FAC system: the
latency--accuracy relation reported here need not transfer to synthesis,
prosody, speaker similarity or perceived accentedness. We do not conduct a perceptual
study because the phone-sequence outputs are not valid FAC stimuli: synthesized
from bare phone strings, they lack the lexical, prosodic and acoustic structure
required to judge naturalness or accentedness. This is a property of the
stimuli rather than of the budget. Training is 1200 steps at fixed budget
over a frozen encoder, a comparison at matched budget rather than at
convergence, though \S\ref{sec:convergence} shows the ranking and exchange
rate hold to $5\times$ that budget; the dense sweep has two
seeds per arm. Its repeatability threshold now comes from a deliberate
four-condition $\times$ four-repeat experiment with a bootstrap interval, but
that threshold is global while the per-condition $\sigma$ it pools varies by a
factor of $3.5$, so marginal decisions near the threshold should be treated as
approximate. \tbuf{}'s I/O term is unmeasured, and compute is characterised on Apple
Silicon and ARM64 Linux only. The encoder comparison in
\S\ref{sec:encoder} compares two pretrained encoder checkpoints. The wav2vec
2.0 result is replicated at a second training seed and re-checked at 6000
steps, while the WavLM curve rests on the seeds of the main sweep; that is
enough to show the exchange rate does not transfer, but not to attribute the
gap to pretraining scale, objective or architecture; and the layer-selection protocols are not
fully symmetric: WavLM's layer 9 was fixed a priori from prior practice,
whereas wav2vec 2.0's was selected by a phonetic probe at one lookahead, though
re-selection at $L{=}0$ returns the same layer.

\section{Conclusion}

For the causal WavLM phone-translation probe, future context reduces PER at an
approximately log-linear average rate of ${\approx}0.045$ per doubling, with no
identifiable knee and measurable returns out to a saturation onset near
$340$\,ms, well beyond PHONOS's 40\,ms translator budget, relative
to which a further 45.3\% reduction is available. That rate, however, is measured
over one backbone: a second causalised encoder with similar zero-lookahead PER
shows only a $3.9\%$ relative endpoint PER reduction from $0$ to $640$\,ms,
against $63.3\%$ for WavLM; trained to 6000 steps the corresponding wav2vec
reduction is $1.8\%$ (\S\ref{sec:encoder}). Neither the magnitude nor the detailed shape of the
lookahead response transfers unchanged across the two encoders tested: WavLM
exhibits a strong smooth diminishing-return curve, whereas wav2vec 2.0 shows a
weak, non-monotonic one. Future-context budgets should therefore be
characterised for the deployed representation rather than inherited from
another backbone. Increasing lookahead strongly changes algorithmic latency
while only weakly affecting measured per-chunk compute over the tested range,
though throughput must still satisfy $\tcmp<c$
(Eq.~\ref{eq:rtf}) to run at all.

\section{Acknowledgements}

This work received no external funding and used no institutional compute: all
GPU results are from free-tier Google Colab (Tesla T4) and all CPU results from
consumer hardware. Thanks to the maintainers of L2-ARCTIC, WavLM, sherpa-onnx
and Piper, whose public releases made a single-author study of this scope
possible.

\section{Compliance with ethical standards}

This work used only the publicly released L2-ARCTIC corpus and involved no new
participant recruitment, interaction or data collection. No listening study
was run, and no claim about perceived accentedness or naturalness is made. The author declares no competing interests.

\bibliographystyle{IEEEtran}
\bibliography{refs}

\end{document}